%% file: main.tex
\documentclass[10pt,twocolumn,letterpaper]{article}

\usepackage[pagenumbers]{cvpr}
\input{preamble}

\definecolor{cvprblue}{rgb}{0.21,0.49,0.74}
\usepackage[pagebackref,breaklinks,colorlinks,allcolors=cvprblue]{hyperref}

\def\confName{CVPR}
\def\confYear{2027}

\title{Panode: World Exploration via Incremental Panoramic Node Generation}
\author{%
\textbf{Yajiao Xiong}\textsuperscript{1,2,3},\quad
\textbf{Youyu Luan}\textsuperscript{1},\quad
\textbf{Xiaoyu Zhou}\textsuperscript{1,2,3},\quad
\textbf{Dingwei Xian}\textsuperscript{1,3},\quad
\textbf{Yongtao Wang}\textsuperscript{1,2,3}\thanks{Corresponding author.}\\[3pt]
{\normalsize\textsuperscript{1}Wangxuan Institute of Computer Technology, Peking University, China}\\
{\normalsize\textsuperscript{2}Beijing Academy of Artificial Intelligence}\\
{\normalsize\textsuperscript{3}VGI Labs Co., Ltd.}\\[2pt]
{\small asdlkj@stu.pku.edu.cn, krm@stu.pku.edu.cn, xyrain.zhou@gmail.com,}\\
{\small x.d.w@stu.pku.edu.cn, wyt@pku.edu.cn}}

\makeatletter
\apptocmd{\@maketitle}{%
  \begin{minipage}{\textwidth}
    \centering
    \includegraphics[width=\linewidth]{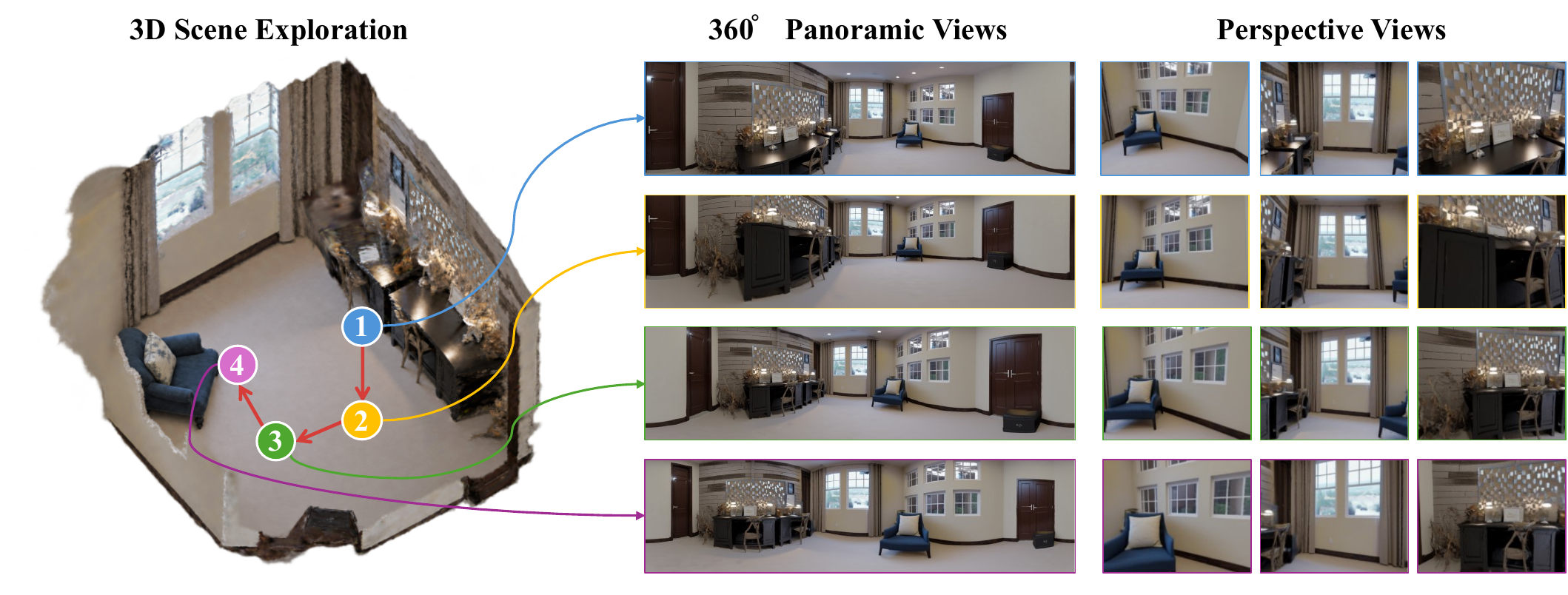}
    \captionof{figure}{\textbf{World exploration through sparse panoramic nodes.} The numbered positions trace an exploration trajectory in the 3D scene (left). Each color links a node to its panorama (center) and to perspective views from the same position (right).}
    \label{fig:teaser}
  \end{minipage}\par\vspace{\textfloatsep}
}{}{\PackageError{panode}{Could not attach teaser to title}{}}
\makeatother

\begin{document}
\maketitle

\input{sec/abstract}
\input{sec/introduction}

\input{sec/related_work}
\input{sec/method}

\input{sec/experiments}
\FloatBarrier
\input{sec/discussion}
{
    \small
    \bibliographystyle{ieeenat_fullname}
    \bibliography{main}
}
\clearpage
\appendix
\twocolumn[{\centering\Large\bfseries Supplementary Material\par\vspace{1em}}]
\input{sec/appendix}
\end{document}

%% file: preamble.tex
\usepackage{amsmath,amssymb,array,multirow,placeins,adjustbox,xurl}
\usepackage{dblfloatfix}
\newcommand{\method}{Panode}

\newcommand{\ind}{\mathbb{1}}

%% file: sec/abstract.tex
\begin{abstract}
Generating explorable worlds from a single image is a foundational capability for interactive content creation. Existing methods mostly expand the world through perspective video generation, leading to error accumulation over long-range exploration. To address this, we present \method{}, which recasts world exploration as sparse panoramic node generation. Instead of densely sampling frames, we build up the world from a sequence of panoramic nodes, each producing a full $360^{\circ}$ observation. At each node, a generative model jointly completes the panoramic RGB and depth, yielding a geometry-consistent omnidirectional observation. The new RGB-D panorama is then lifted into a 3D Gaussian scene and refined via sliding-window optimization over recent nodes. For efficient exploration, we further design an active trajectory planner that chooses the next node by balancing exploration value against motion feasibility. By tightly coupling generation, reconstruction, and planning, \method{} progressively expands a single image into a coherent, explorable world. Experiments demonstrate that \method{} achieves strong generation quality and exploration efficiency.
\end{abstract}

%% file: sec/introduction.tex
\section{Introduction}
\label{sec:intro}

Turning a single image into an explorable world has attracted increasing interest in visual content creation and immersive applications. Such a system must progressively expand the world as the viewpoint moves while keeping appearance and geometry consistent across observations.

Existing methods extend a single image through perspective video generation~\citep{liang2025wonderland,sun2025dimensionx,schneider2025worldexplorer}. Constrained by a narrow field of view, these methods must synthesize several views at each location to complete the scene, which inflates generation cost and introduces cross-view inconsistencies. Panoramas offer full angular coverage from a single position, and recent work leverages panoramic videos for long-horizon world generation~\citep{yang2025matrix3d,liu2026omniroam,hyworld2026,hunyuanworld2025}. Adjacent panoramic frames in such panoramic videos, however, largely overlap in prior context and thus raise concerns about information efficiency and computational cost. Their wide field of view further complicates video spatial consistency. Such pipelines also treat dense video synthesis and 3D reconstruction as separate sequential stages, where reconstruction struggles to handle inconsistencies introduced by generation.

\begin{figure}[!htb]
\centering
\includegraphics[width=\linewidth]{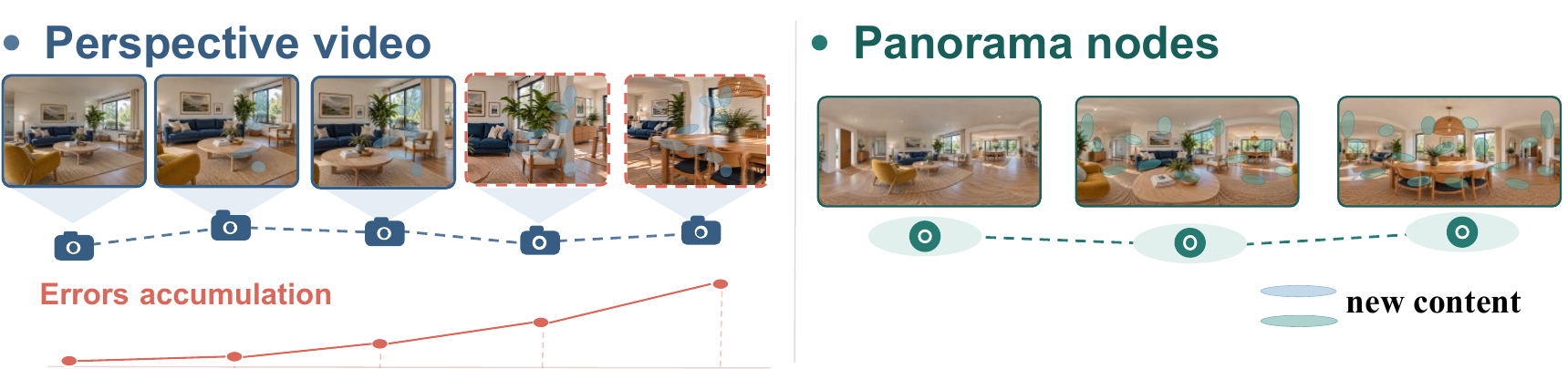}
\caption{\textbf{Panoramic nodes vs. perspective video.} A panoramic node covers $360^\circ$ from one observation, avoiding the dense sampling and frame-wise error accumulation of perspective video.}
\label{fig:motivation}
\end{figure}

Our key insight is that world exploration can be recast as sparse panoramic node generation: instead of densely sampling frames along a trajectory, we build up the world from a sparse sequence of panoramic nodes, each producing a full $360^{\circ}$ observation at a viewpoint. This avoids both the redundancy of panoramic video and the cross-view inconsistency of perspective synthesis, as shown in Figure~\ref{fig:motivation}.

To this end, we propose \method{}, a framework for world exploration via panoramic node generation. Given a single input panorama, \method{} initializes a 3D Gaussian scene as its persistent world state. At each node, a generative model jointly completes the panoramic RGB and depth, and the reconstruction module lifts them into 3D Gaussians~\citep{kerbl2023gaussians} and refines them via sliding-window optimization, with an adjacency graph to keep the world consistent across nodes. Given the updated world state, the planner selects the next node from the current surface geometry, closing the loop for on-demand world expansion driven by interaction.

Our main contributions are:
\begin{itemize}
\item \textbf{A world exploration framework via panoramic node generation.} We propose \method{}, a framework for world exploration that recasts the task as generating a sparse sequence of panoramic nodes, enabling efficient scene expansion from a single image.
\item \textbf{Joint panoramic RGB-D view completion.} We train a completion model that jointly recovers panoramic RGB and depth at each node.
\item \textbf{Adjacency-aware incremental update.} An incremental Gaussian update that couples neighboring Gaussians through an adjacency graph, stabilizing local surface structure and mitigating error accumulation across successive nodes.
\end{itemize}
\begin{figure*}[!t]
\centering
\includegraphics[width=\linewidth]{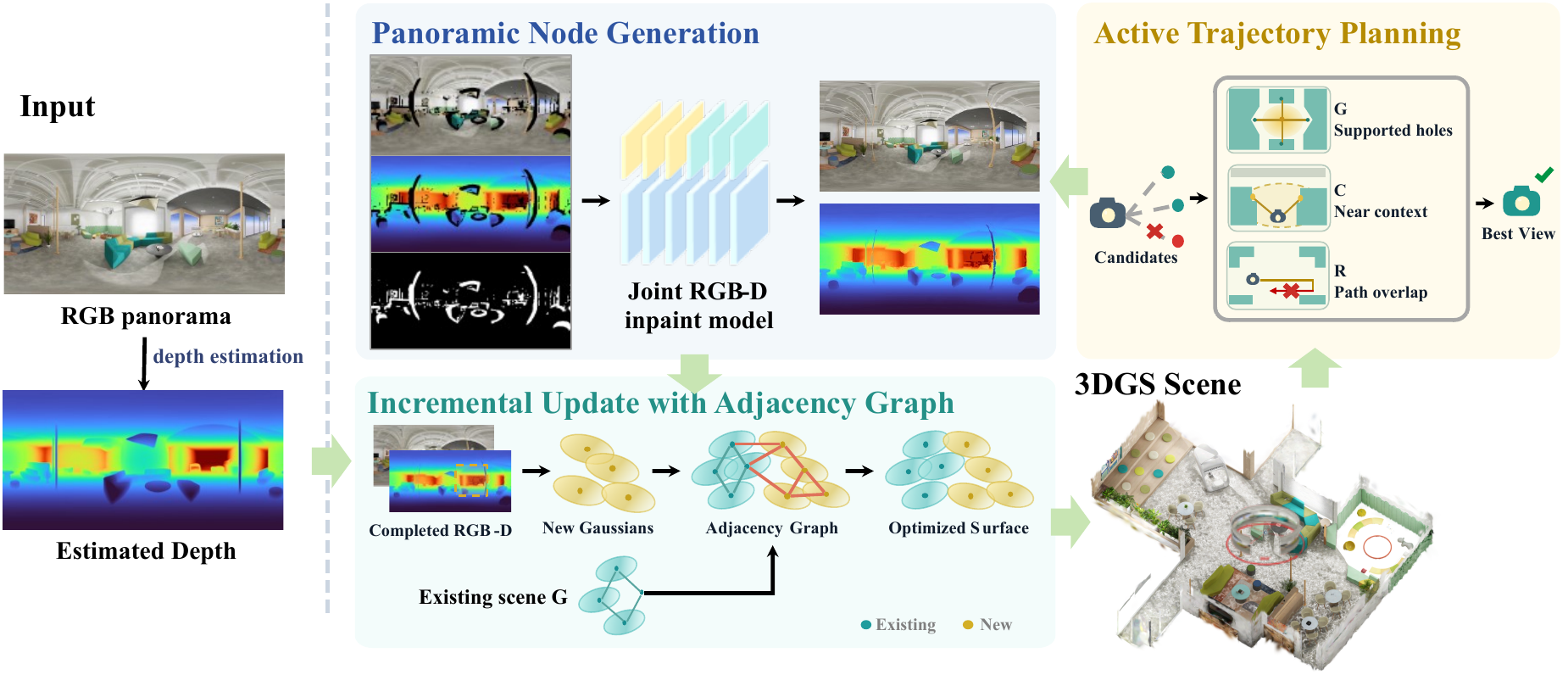}
\caption{Overview of \method{}. At each node, a joint RGB-D completion model turns the rendered partial view into a full panoramic observation, which is then merged into the Gaussian scene by an adjacency-aware incremental update. An active planner selects the next node, closing the loop of panoramic node generation.}
\label{fig:pipeline}
\end{figure*}

%% file: sec/related_work.tex
\section{Related Work}
\subsection{Panorama Generation}
Panorama generation aims to synthesize a $360^\circ$ view from text or limited-field-of-view inputs. PanoDiffusion~\citep{wu2024panodiffusion} adapts the generative prior of a pretrained diffusion model to panorama completion, and the recent HY-Pano 2.0~\citep{hyworld2026} further supports generating high-fidelity ERP panoramas from text or a single perspective image. Panoramic video generation further requires consistency across frames over the full spherical field of view~\citep{yang2025matrix3d,liu2026omniroam,wang2024dvd,liu2025dynamicscaler}. These methods focus on producing 2D panoramic images or videos, and do not directly yield a world that can be freely explored.

\subsection{World Generation}
Early works build an explorable world by generating a panorama and reconstructing it into 3D. PanoDreamer~\citep{paliwal2025panodreamer} and One2Scene~\citep{wang2026one2scene} generate panoramas from image or text and use them for 3D reconstruction; in particular, One2Scene reprojects panoramic content into multiple perspective views or sparse anchors before handing them to a multi-view reconstruction module. Constrained to a single panoramic observation, these methods cover only the immediate surroundings and cannot support long-range exploration.

Recent methods further combine video generation with 3D reconstruction to enlarge the accessible region. Perspective-video-based methods synthesize multi-view sequences along a given camera trajectory and then recover a 3D representation through per-scene iterative Gaussian optimization~\citep{zhang2025scenesplatter,sun2025dimensionx}. With advances in feed-forward reconstruction~\citep{charatan2024pixelsplat,chen2024mvsplat}, Wonderland~\citep{liang2025wonderland} further predicts 3DGS directly from the latent representations of a video diffusion model, and VideoScene~\citep{wang2025videoscene} combines video generation with sparse-view reconstruction to reduce construction cost. Constrained by the perspective field of view, the spatial coverage of such methods typically depends on the chosen trajectory and video length. Panoramic-video-based methods expand the spatial coverage: HunyuanWorld~\citep{hunyuanworld2025}, Matrix-3D~\citep{yang2025matrix3d}, and OmniRoam~\citep{liu2026omniroam} couple trajectory-controlled panoramic video generation with panoramic 3D reconstruction. These methods typically treat video generation and 3D reconstruction as sequential stages over dense frames, leading to redundant computation and error accumulation.

%% file: sec/method.tex
\section{Method}
\label{sec:method}

Given a single RGB panorama $I_0\in[0,1]^{H\times W\times3}$, our goal is to synthesize panoramic observations at different locations for efficient and consistent world exploration. We denote the target scene by a Gaussian representation $\mathcal G$, viewpoints by $\mathbf c_i\in\mathbb R^3$, and their panoramic RGB-D observations by $\mathcal O_i=(I_i,D_i)$, where $I_i$ is the RGB image and $D_i$ the radial depth map. Observations across viewpoints must remain consistent to jointly support the reconstruction of a renderable scene $\mathcal G$. An overview of \method{} is illustrated in Figure~\ref{fig:pipeline}.

\subsection{Preliminaries}
\label{sec:preliminaries}

\paragraph{Panoramic image generation.}
Panoramas are typically represented in equirectangular projection (ERP), which maps the full spherical field of view onto a rectangular image plane. Recent panoramic generators~\citep{hyworld2026} adopt flow matching in a VAE latent space. Let $z_0$ be the clean latent of a panorama and $\epsilon\sim\mathcal N(0,I)$ a Gaussian noise sample; along a linear schedule $\sigma_\tau\in[0,1]$, the noisy latent and the target velocity are defined as
\begin{equation}
z_\tau=(1-\sigma_\tau)z_0+\sigma_\tau\epsilon,\qquad v^*(z_0,\epsilon)=\epsilon-z_0.
\end{equation}
A network $v_\theta(z_\tau,\tau;c)$ is trained to regress this velocity field under a condition $c$, such as text or a reference image, and the clean latent is recovered by ODE integration from noise at inference.

\paragraph{ERP-based 3D reconstruction.}
ERP maps longitude $\theta\in[-\pi,\pi)$ and latitude $\phi\in[-\pi/2,\pi/2]$ to image coordinates, so each pixel corresponds to a ray on the unit sphere $\mathbf r(\theta,\phi)=(\cos\phi\sin\theta,\sin\phi,\cos\phi\cos\theta)^\top$. Given a camera center $\mathbf c$ and the radial depth $D(\theta,\phi)$ along the ray, the pixel is lifted to a 3D point $\mathbf x=\mathbf c+D(\theta,\phi)\mathbf r(\theta,\phi)$. From these points a 3DGS representation~\citep{kerbl2023gaussians} can be optimized to recover details. To render pixel $(\theta,\phi)$, Gaussians hit by a sampled spherical ray are sorted in depth order and their colors are alpha-blended as
\begin{equation}
C(\theta,\phi)=\sum_{i=1}^{N}c_i\,\alpha_i\prod_{j<i}(1-\alpha_j),
\end{equation}
where $c_i$ and $\alpha_i$ denote the color and opacity of the $i$-th Gaussian along the ray.

\subsection{Panoramic Node Generation}
\label{sec:completion}

\begin{figure*}[!t]
\centering
\includegraphics[width=\linewidth]{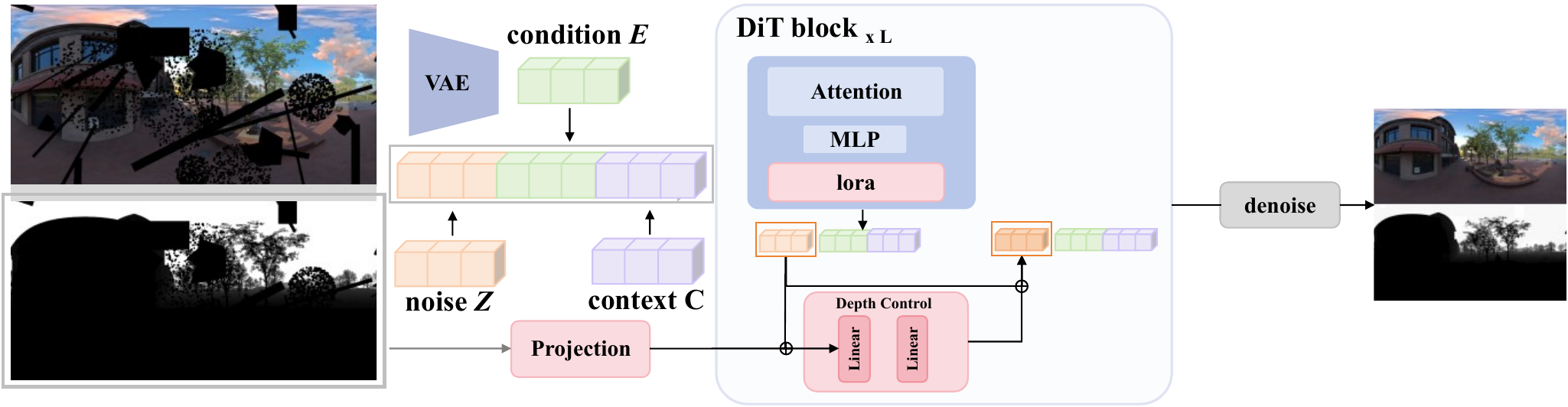}
\caption{Joint panoramic RGB-D completion model. Noisy, condition, and context latents are encoded and concatenated as input to the DiT. The depth-control branch takes the depth from the edit condition and injects residuals into the generation tokens at each layer. At inference, denoising recovers the complete RGB and depth.}
\label{fig:rgbd}
\end{figure*}

Given the input panorama $I_0$ and its estimated depth, we initialize a 3D Gaussian scene $\mathcal G$ by lifting pixels to points and briefly optimizing the Gaussians against $I_0$. At a new viewpoint, rendering $\mathcal G$ produces a partial RGB panorama $\tilde I$, depth $\tilde D$, and a mask $M$ marking pixels to be completed. Completing RGB alone leaves the geometry of new content underdetermined, while completing appearance and depth in separate branches easily introduces cross-modal inconsistency. We therefore finetune a panoramic generator to jointly complete RGB and depth in a unified representation, augmented with a dedicated depth-control branch, as illustrated in Figure~\ref{fig:rgbd}.

\paragraph{Joint RGB-D representation.}
We form a joint RGB-D image from the partial observation $(\tilde I,\tilde D)$ by normalizing the partial depth and replicating it across three channels as $g(\tilde D)$, then concatenating with $\tilde I$ along the height axis as $J=\operatorname{Concat}_{H}(\tilde I,\,S,\,g(\tilde D))$, where $S$ is a separator band. $J$ is VAE-encoded into the edit condition $E$, and previously observed RGB-D panoramas are independently encoded as context $C$. Together with a noise latent $Z$, they are concatenated along the sequence dimension as $[Z;E;C]$, so that joint attention in each DiT layer lets the completion leverage both the currently visible regions and the history. We then integrate $v_\theta$ from $Z$ via an ODE solver to recover the clean latent, decode it and split into RGB and depth halves; the depth channels are averaged into a single-channel normalized map, and a robust scale-and-shift alignment against the known-region depth yields the final RGB-D observation.

\paragraph{Layer-wise depth control.}
Since the depth signal in the joint image is easily dominated by the visually richer RGB stream, we add a dedicated depth-control branch to strengthen depth generation. The depth part of the edit condition $E$ passes through a projection layer to form the depth condition $q_D$, and after every DiT block the branch predicts a residual that updates only the generation stream:
\begin{equation}
h_{\mathrm{gen}}\leftarrow h_{\mathrm{gen}}+C_\ell(h_{\mathrm{gen}},q_D),
\end{equation}
where $C_\ell$ is the control branch of layer $\ell$ with a zero-initialized output projection, and $h_{\mathrm{gen}}$ denotes the hidden features of the noise latent $Z$, so that the condition tokens $C$ and $E$ remain untouched.

\begin{table*}[!t]
\centering\small
\setlength{\tabcolsep}{1pt}
\caption{Panoramic RGB-D completion at three missing ratios. Our method consistently outperforms prior approaches across all mask ratios.}
\label{tab:completion}
\resizebox{.88\linewidth}{!}{%
\begin{tabular}{lcccc cccc cccc}
\toprule
\multirow{2}{*}{Method} & \multicolumn{4}{c}{$10\%$ miss.} & \multicolumn{4}{c}{$25\%$ miss.} & \multicolumn{4}{c}{$50\%$ miss.}\\
\cmidrule(lr){2-5}\cmidrule(lr){6-9}\cmidrule(lr){10-13}
 & PSNR $\uparrow$ & LPIPS $\downarrow$ & AbsRel $\downarrow$ & $\delta_1$ $\uparrow$
 & PSNR $\uparrow$ & LPIPS $\downarrow$ & AbsRel $\downarrow$ & $\delta_1$ $\uparrow$
 & PSNR $\uparrow$ & LPIPS $\downarrow$ & AbsRel $\downarrow$ & $\delta_1$ $\uparrow$\\
\midrule
Qwen-Image & 17.36 & 0.216 & 1.883 & 0.129 & 13.03 & 0.434 & 2.610 & 0.098 & 10.05 & 0.651 & 2.898 & 0.096\\
GenRC           & 25.98 & 0.089 & 0.349 & 0.811 & 22.31 & 0.204 & 0.530 & 0.792 & 18.85 & 0.383 & 0.515 & 0.744\\
\textbf{Ours}   & \textbf{39.70} & \textbf{0.008} & \textbf{0.100} & \textbf{0.914} & \textbf{35.75} & \textbf{0.018} & \textbf{0.103} & \textbf{0.918} & \textbf{32.77} & \textbf{0.034} & \textbf{0.101} & \textbf{0.916}\\
\bottomrule
\end{tabular}%
}
\end{table*}

\paragraph{Training.}
We construct partial-full pairs by applying various masks with different distributions to full RGB-D panoramas; the masks cover boundary gaps, stripes, cracks, and speckle holes to simulate rendering deficiencies. The full RGB-D image is VAE-encoded into the clean latent $Z_0$, from which we sample the noisy latent under the flow-matching schedule of Section~\ref{sec:preliminaries}, $Z_\tau=(1-\sigma_\tau)Z_0+\sigma_\tau\epsilon$, and take it as $Z$ in place of the pure noise used at inference. We freeze the VAE, apply LoRA finetuning to the DiT, and fully train the depth-control branch.

The velocity regressor is conditioned on the edit condition $E$ and the depth control signal $q_D$. The training loss couples a global flow-matching term with a mask-focused term over the missing region:
\begin{equation}
\mathcal L=\mathcal L_{\mathrm{flow}}+\lambda\mathcal L_{\mathrm{hole}}.
\end{equation}
$\mathcal L_{\mathrm{RGB}}^k$ is the L1 error between rendered and target RGB, augmented with a D-SSIM term to preserve local structure. $\mathcal L_D^k$ measures the L1 discrepancy between rendered radial depth and the completed depth $D_k$, so that the Gaussians remain grounded on the observed surfaces. $\mathcal L_A^k$ penalizes $|\bar\alpha_k - 1|$ over the rendered accumulated alpha $\bar\alpha_k$, discouraging translucent gaps and ensuring the surface is fully covered. $\mathcal L_S^k$ uses the cosine dissimilarity $1-\widehat{\mathbf n}_G\!\cdot\!\widehat{\mathbf n}_D$ to align the rendered normal $\widehat{\mathbf n}_G$ with the normal $\widehat{\mathbf n}_D$ derived by finite differences on the rendered depth, which keeps neighboring Gaussians flat on the same surface and suppresses spiky outliers. Together with $\mathcal L_{\mathrm{adj}}$, these four terms couple photometric fidelity, geometric grounding, opacity closure, and local flatness into a single joint objective. Since we operate on ERP panoramas, all pixel-level losses are further weighted by the spherical area factor $\cos\phi$ to remove the pole-oversampling bias.

\subsection{Incremental Update with Adjacency Graph}
\label{sec:reconstruction}

Given a new RGB-D panorama, this module merges it into the current Gaussian scene $\mathcal G$. Since pixel-level losses supervise each Gaussian's projected appearance independently and impose no constraint on their geometric relations, few-step optimization accumulates error across incremental updates. We address this by imposing an adjacency graph that ties neighboring Gaussians together during optimization.

\paragraph{Gaussian initialization.}
We initialize $\mathcal G$ from the input RGB-D as a set of thin, surface-aligned Gaussians. We set each Gaussian's tangential scale to the spherical arc length subtended by its pixel on the ERP panorama, and its normal scale to a small fraction of the tangential scale, so that the Gaussian conforms to the underlying surface.

\paragraph{Gaussian adjacency graph.}
We build an adjacency graph over Gaussians, initialized by the four-neighborhood on the ERP grid. At each subsequent node, we append edges for newly added Gaussians and further retrieve existing Gaussians within distance and normal-angle thresholds in 3D space using a KD-tree, yielding an adjacency graph $E$ that covers both intra-frame and cross-frame neighbors. When one endpoint is removed by subsequent artifact pruning, all edges attached to it are removed together.

For each edge $(i,j)$, we quantify endpoint alignment by the geometric mean of the alpha each Gaussian contributes at the other's center, with $\alpha_{i\to j}=o_j\exp(-\tfrac12\Delta_{ij}^\top\Sigma_j^{-1}\Delta_{ij})$ and $\alpha_{j\to i}$ defined symmetrically. The adjacency affinity is
\begin{equation}
\rho_{ij} = -\log\sqrt{\alpha_{i\to j}\,\alpha_{j\to i}},
\end{equation}
where $\boldsymbol\mu_i,\Sigma_i,o_i$ denote the center, covariance, and opacity of Gaussian $i$, and $\Delta_{ij}=\boldsymbol\mu_j-\boldsymbol\mu_i$ (see Appendix~\ref{app:adjacency} for the full derivation). A smaller $\rho_{ij}$ indicates that the two Gaussians lie within each other's response range with sufficient opacity.

Using the value $\rho^0_{ij}$ at edge creation as a soft anchor, we regularize Gaussian optimization by an adjacency-consistency loss:
\begin{equation}
\mathcal L_{\mathrm{adj}} = \frac{\sum_{(i,j)\in E}\lambda_{ij}\bigl[\log(\rho_{ij}/\rho^0_{ij})\bigr]^2}{\sum_{(i,j)\in E}\lambda_{ij}},
\end{equation}
where $\lambda_{ij}$ normalizes over Gaussian area and node degree. Unlike hard constraints that lock Gaussians onto a plane, $\mathcal L_{\mathrm{adj}}$ leaves each Gaussian free to fit the reconstruction while requiring neighbors to move together, thereby stabilizing the seam structure between Gaussians.

\begin{figure}[!t]
\centering
\includegraphics[width=\linewidth]{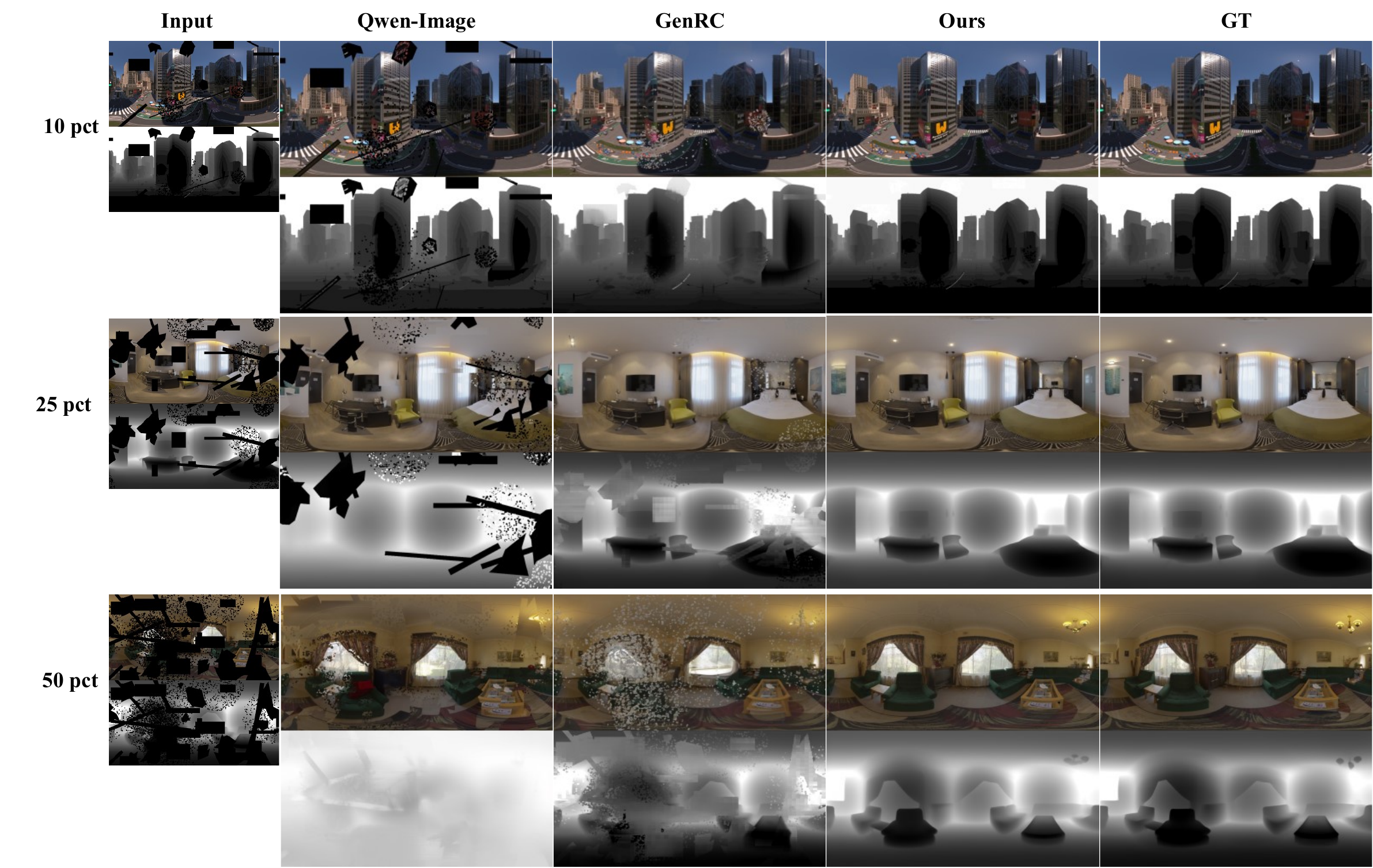}
\caption{Qualitative completion results at $10\%/25\%/50\%$ missing ratios. Our joint model keeps RGB and depth consistent even at high missing ratios.}
\label{fig:respaint}
\end{figure}

\begin{figure*}[!t]
\centering
\includegraphics[width=\linewidth]{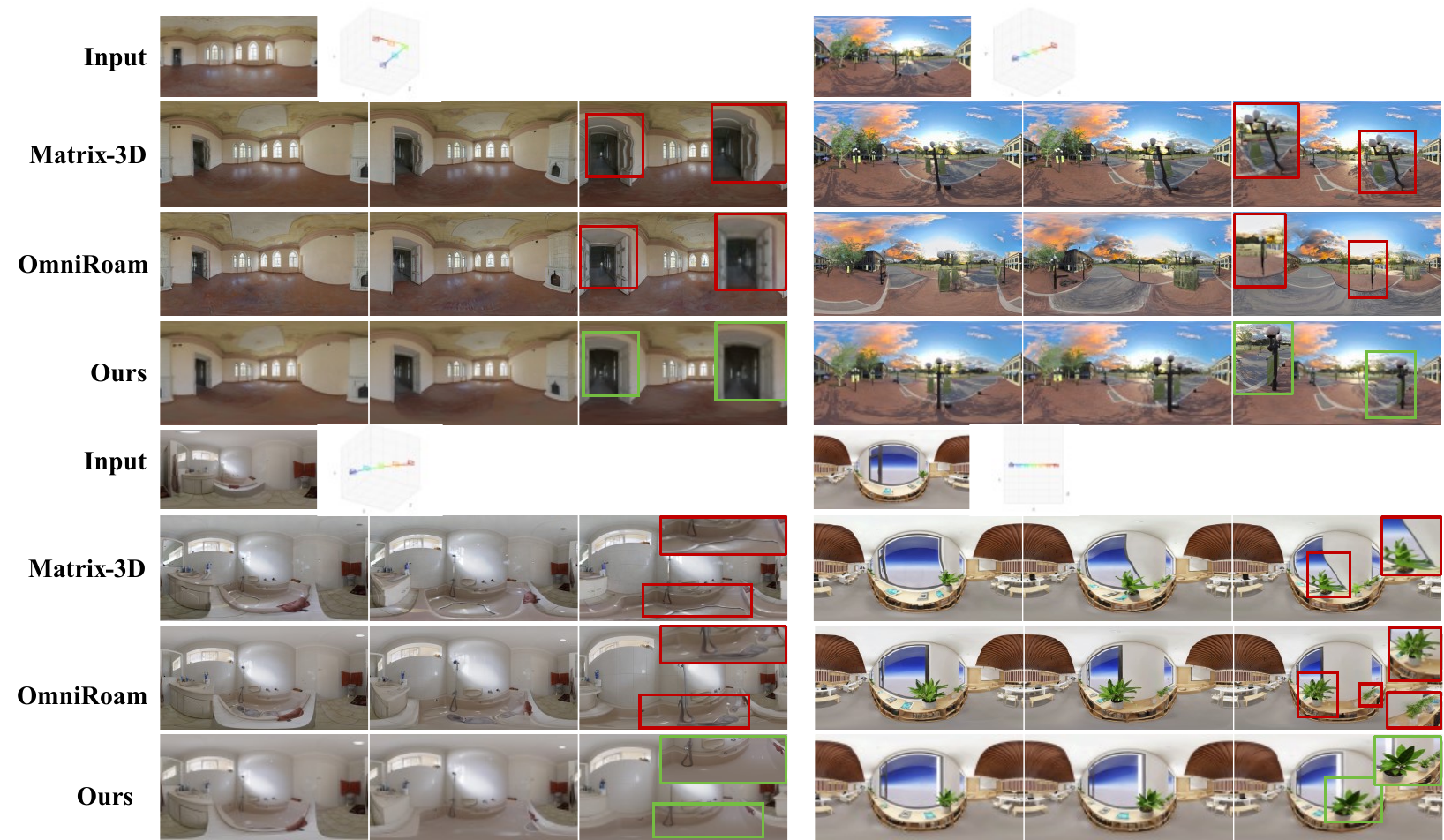}
\caption{Qualitative Comparison of World Exploration. Our method produces more consistent results along the trajectory on both indoor and outdoor scenes.}
\label{fig:scenegen}
\end{figure*}

\paragraph{Joint optimization.}
At each node, old Gaussians whose projected centers fall in the artifact region $B_t$ (details in Appendix~\ref{app:artifact}) are pruned by visibility, and new Gaussians are instantiated by per-pixel back-projection within $M_t$ with scales set as above. We then jointly optimize all Gaussians with a small number of iterations over a sliding window of frames $\{\mathcal O_k\}_{k=t-w}^{t}$:
\begin{equation}
\mathcal L_t = \sum_{k=t-w}^{t}\bigl(\mathcal L_{\mathrm{RGB}}^k + \mathcal L_D^k + \mathcal L_A^k + \mathcal L_S^k\bigr) + \mathcal L_{\mathrm{adj}}.
\end{equation}
$\mathcal L_{\mathrm{RGB}}^k$ and $\mathcal L_D^k$ are the RGB and radial-depth reconstruction errors. $\mathcal L_A^k$ encourages the accumulated alpha to approach $1$ to ensure surface coverage. $\mathcal L_S^k$ aligns the rendered normal $\widehat{\mathbf n}_G$ with the normal $\widehat{\mathbf n}_D$ derived from the rendered depth, keeping Gaussians flat on the surface. Since we operate on ERP panoramas, all pixel-level losses are weighted by the spherical area factor $\cos\phi$ to remove the pole-oversampling bias.

\begin{figure*}[!t]
\centering
\includegraphics[width=\linewidth]{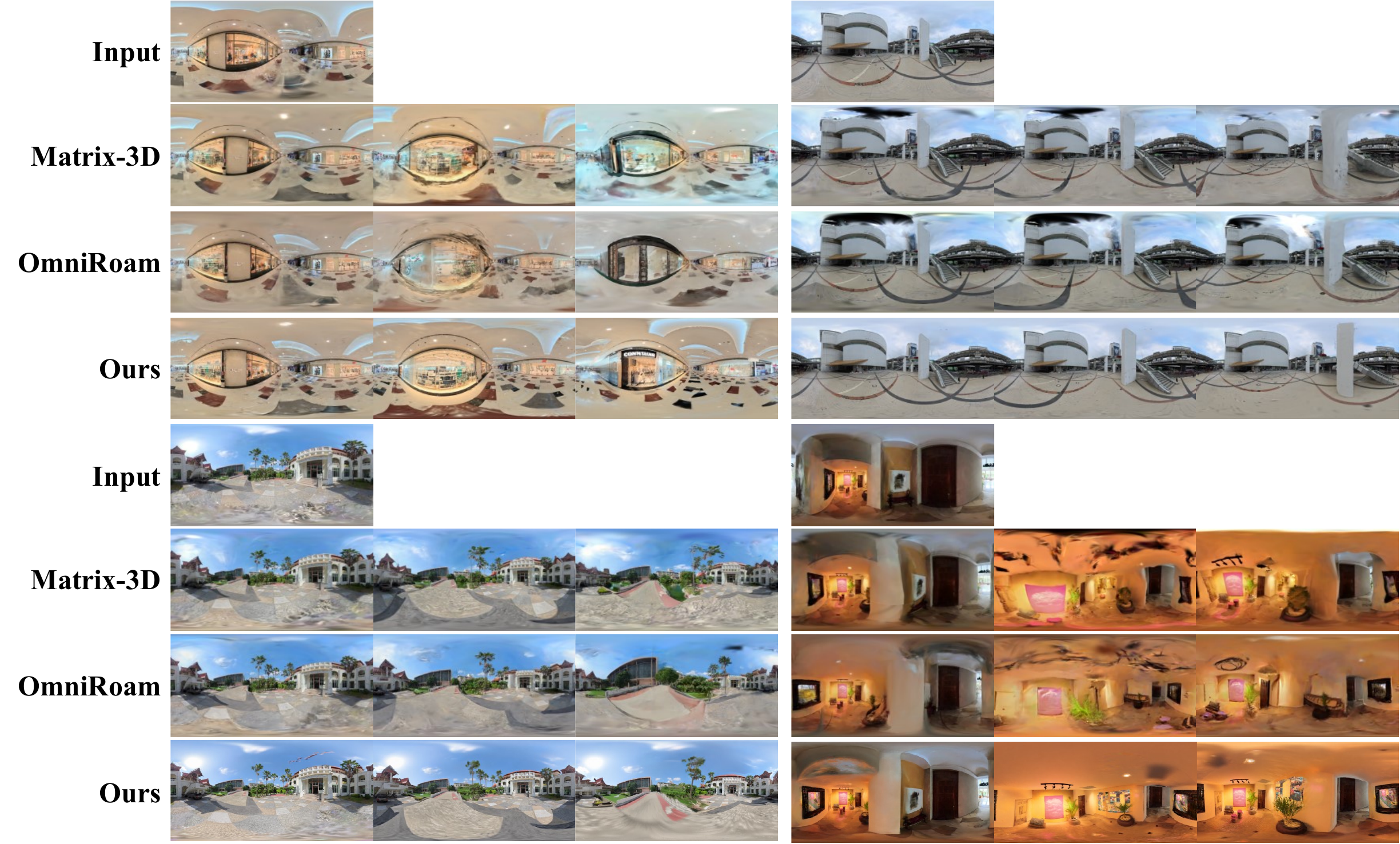}
\caption{Qualitative Comparison of Long-distance novel-view rendering. Our method preserves more consistent structure and appearance at distant viewpoints.}
\label{fig:res_render}

\par\medskip
\begin{minipage}[t]{\columnwidth}
\centering\small
\captionof{table}{Quantitative Comparison of World Exploration. Our method outperforms video-based baselines while achieving better efficiency.}
\label{tab:scenegen}
\begin{adjustbox}{max width=\linewidth}
\begin{tabular}{lcccc}
\toprule
Method & PSNR $\uparrow$ & SSIM $\uparrow$ & LPIPS $\downarrow$ & Time / trajectory(s) $\downarrow$\\
\midrule
Matrix-3D          & 19.85 & 0.707 & 0.267 & 1636.85\\
OmniRoam           & 16.78 & 0.608 & 0.319 & 657.77\\
\textbf{Ours} & \textbf{20.68} & \textbf{0.735} & \textbf{0.186} & \textbf{153.85}\\
\bottomrule
\end{tabular}
\end{adjustbox}
\end{minipage}%
\hfill\begin{minipage}[t]{\columnwidth}
\centering\small
\setlength{\tabcolsep}{2pt}
\captionof{table}{Quantitative Comparison of novel-view rendering.}
\label{tab:render_overmaps}
\begin{adjustbox}{max width=\linewidth}
\begin{tabular}{lcccc}
\toprule
Method & PSNR $\uparrow$ & SSIM $\uparrow$ & LPIPS $\downarrow$ & Total (min) $\downarrow$\\
\midrule
OmniRoam & 15.047 & 0.602 & 0.504 & 20.41\\
Matrix-3D & 16.072 & 0.633 & 0.507 & 36.28\\
\textbf{Ours} & \textbf{19.385} & \textbf{0.701} & \textbf{0.253} & \textbf{2.56}\\
\bottomrule
\end{tabular}
\end{adjustbox}
\end{minipage}%
\end{figure*}

\subsection{Active Trajectory Planning}
\label{sec:planning}

We select the next node to maximize an exploration reward under a geometric feasibility constraint. Given the current Gaussian state $\mathcal S_t$ and a candidate move direction $a$, the planner scores each candidate by a completion-benefit gain $\mathcal R_{\mathrm{gain}}(a)$ gated by a feasibility indicator $\mathcal C(a\mid\mathcal S_t)\in\{0,1\}$, and picks the action of the highest reward:
\begin{equation}
a_t^\star = \arg\max_{a}\ \mathcal R_{\mathrm{gain}}(a)\cdot \ind\!\left[\mathcal C(a\mid\mathcal S_t)=1\right].
\end{equation}

\paragraph{Scale-adaptive candidates.}
From the sky-excluded ERP-weighted median depth $D$ of the current viewpoint and a fixed angular shift $\alpha$, we set a scene-adaptive base step $s=D\tan\alpha$ and retain $\{0.5,1.0,1.5\}\,s$ as candidate poses along each action $a$.

Using the surface map maintained in Section~\ref{sec:reconstruction}, we densely sample points along each candidate path and set $\mathcal C(a\mid\mathcal S_t)=1$ only if every sample keeps a clearance of at least $\delta$ from the nearest observed surface. If no candidate is feasible at the current scale, we fall back to a step-shrinking strategy: the base step $s$ is halved, and this halving repeats until at least one candidate becomes feasible or the step falls below a minimum length.

\paragraph{Exploration reward.}
For each candidate $a$ that passes the feasibility check, we render a low-resolution preview at that pose to obtain a partial panorama and a hole mask. We define the exploration reward as
\begin{equation}
\mathcal R_{\mathrm{gain}}(a) = G(a)\cdot C(a)\cdot(1-0.1\,R(a)),
\end{equation}
where $G$, $C$, and $R$ denote the supported-hole gain, the near-context coverage, and the redundancy penalty, respectively. It favors viewpoints that reveal new content while preserving sufficient geometric context.

$G$ quantifies the new content revealed by the candidate. For each pixel in the hole mask, we locate the nearest valid foreground neighbors on both sides along the horizontal and vertical directions, and denote their 3D distance by $d$. The support strength is defined as $w=\max(1-d/(2s_0),0)$, where $s_0=D_0\tan\alpha$ is the reference step scale estimated at the first frame. We take the larger of the horizontal and vertical support strengths as the per-pixel value $w(p)$, and aggregate it under latitude weighting:
\begin{equation}
G(a) = \frac{\sum_{p\in\mathcal H(a)}w(p)\cos\phi_p}{\sum_{p}\cos\phi_p},
\end{equation}
where $\mathcal H(a)$ is the set of hole pixels in the candidate preview. This prevents wide holes or distant gaps from earning high rewards purely by mask area. The near-context coverage $C$ complements $G$ by rewarding nearby, reusable geometry: we collect foreground pixels $\mathcal F(a)$ whose depth lies below the threshold $d_c=s_0/\tan\alpha$, and take their latitude-weighted area fraction similarly. Finally, $R$ discourages retraversal along previous paths: it is the fraction of the current step overlapping with prior collinear steps, pushing the planner toward unexplored directions.
\begin{table*}[t]
\begin{minipage}[t]{\columnwidth}
\centering\small
\setlength{\tabcolsep}{1pt}
\caption{Ablation of joint panoramic RGB-D completion.}
\label{tab:completion_ablation}
\begin{adjustbox}{max width=\linewidth}
\begin{tabular}{lcccc}
\toprule
Setting & PSNR $\uparrow$ & LPIPS $\downarrow$ & AbsRel $\downarrow$ & $\delta_1$ $\uparrow$\\
\midrule
\textbf{Ours} & \textbf{28.139} & \textbf{0.063} & \textbf{0.235} & \textbf{0.960}\\
w/o depth control & 26.085 & 0.162 & 0.467 & 0.839\\
w/o context & 23.874 & 0.305 & 0.382 & 0.915\\
\bottomrule
\end{tabular}
\end{adjustbox}
\end{minipage}%
\hfill\begin{minipage}[t]{\columnwidth}
\centering\small
\setlength{\tabcolsep}{6pt}
\caption{Ablation of the adjacency-aware update.}
\label{tab:ablation_adj}
\begin{adjustbox}{max width=\linewidth}
\begin{tabular}{lcccc}
\toprule
Setting & PSNR $\uparrow$ & LPIPS $\downarrow$ & Holes $\downarrow$ & AbsRel $\downarrow$\\
\midrule
w/o the graph & 18.142 & 0.234 & 0.181 & 0.333\\
w/o the adjacency loss & 18.087 & 0.293 & 0.178 & 0.335\\
\textbf{Ours} & \textbf{20.140} & \textbf{0.215} & \textbf{0.076} & \textbf{0.330}\\
\bottomrule
\end{tabular}
\end{adjustbox}
\end{minipage}%
\end{table*}

%% file: sec/experiments.tex
\section{Experiments}
\label{sec:experiments}

\subsection{Experimental Setup}
\label{sec:setup}

\paragraph{Implementation details.}
We fine-tune the joint RGB-D completion model from Qwen-Image-Edit-2509~\citep{qwen2025image}. The VAE and the multimodal condition encoders are frozen; we apply LoRA fine-tuning to the DiT with rank/alpha both set to $64$, and fully train the depth-control branch. Panoramas are represented in ERP at a resolution of $640\times1280$. We use AdamW with a learning rate of $10^{-5}$ and weight decay $0.01$. Standard inference performs $40$ ODE steps and can be switched to a $4$-step Lightning schedule~\citep{lin2024sdxllightning}. Training is carried out on 8$\times$RTX PRO 6000 GPUs. The Gaussian scene is optimized for $800$ steps at initialization and $100$ steps per incremental update, with a keyframe window of length $4$. More details are illustrated in Appendix~\ref{app:context_training}.

\paragraph{Datasets.}
For the joint RGB-D completion model, we construct a dataset from three panoramic datasets: DAP~\citep{lin2025dap}, Matterport3D360~\citep{chang2017matterport3d}, and Omni360-Scene~\citep{ge2026airsim360}, covering both indoor and outdoor environments. The collection is split into a training set used to finetune the completion model and a validation set of $60$ panoramas ($20$ per dataset).

For world exploration, we build the benchmark on the InteriorGS dataset~\citep{interiorgs2025} following the protocol of OmniRoam~\citep{liu2026omniroam}. InteriorGS provides high-quality indoor 3D scenes, each equipped with a renderable 3DGS representation that can produce RGB panoramas along reference trajectories as well as independent probe views. We select $20$ scenes from it and sample two trajectories per scene, yielding $40$ trajectories for evaluation.

\paragraph{Baselines.}
For panoramic RGB-D completion, we compare with perspective-based completion~\citep{li2024genrc} and general image editing~\citep{qwen2025image}. The former completes perspective tiles and estimates depth; the latter completes RGB and depth separately from masked inputs. All methods use identical images, masks, prompts, and evaluation resolution, without historical context.

For world exploration, we compare with panoramic-video-based approaches~\citep{yang2025matrix3d,liu2026omniroam}. All methods start from the same RGB panorama and follow the same InteriorGS trajectory. We parameterize each trajectory at constant velocity and evaluate six aligned poses at normalized arc lengths $s_j=j/6$ ($j=1,\ldots,6$). Our method generates a panoramic node at each pose, while the baselines provide the corresponding video frames. All outputs share the same ERP orientation and resolution.

\begin{figure}[!htb]
\centering
\includegraphics[width=\linewidth]{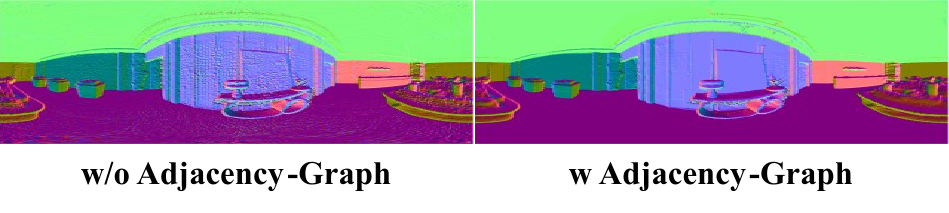}
\vspace{-20pt}
\caption{Normal comparison of the adjacency ablation. The full module yields markedly smoother surfaces.}
\label{fig:ablation_adj}
\end{figure}

\begin{figure}[!htb]
\centering
\vspace{-10pt}
\includegraphics[width=.62\linewidth]{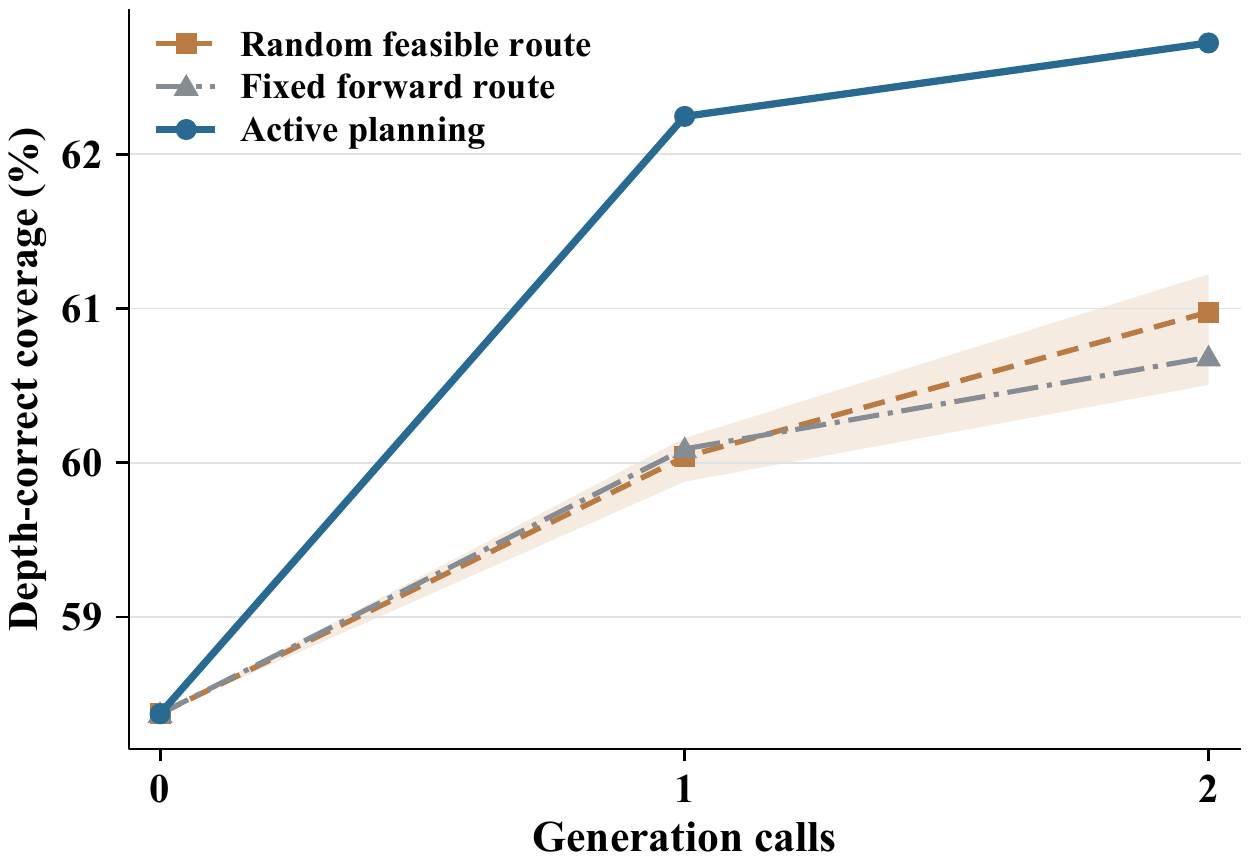}
\caption{Ablation of active planning. The active planner achieves higher coverage.}
\label{fig:ablation_plan}
\vspace{-10pt}
\end{figure}

\subsection{Comparison Results}
\label{sec:comparison}

\paragraph{Panoramic RGB-D completion.}
We evaluate all methods on the $60$-panorama test set at three missing ratios ($10\%$, $25\%$, and $50\%$). PSNR, LPIPS, AbsRel, and $\delta_1$ are computed on the full ERP panorama. As reported in Table~\ref{tab:completion}, \method{} significantly outperforms the baselines under all ratios in both RGB and depth metrics; in particular, at the high missing ratio ($50\%$), it still produces stable RGB appearance and structurally reasonable depth. Figure~\ref{fig:respaint} gives qualitative comparisons under different missing ratios.

\paragraph{World exploration.}
On the InteriorGS benchmark, we compute PSNR, SSIM, and LPIPS on the generated panoramas at aligned trajectory positions after converting all outputs to the same ERP orientation and $1024\times512$ resolution. The reported runtime includes node generation and incremental 3DGS optimization for \method{}, but panorama generation only for the baselines; a full breakdown appears in Appendix~\ref{app:runtime}.

Table~\ref{tab:scenegen} shows that our method achieves the best rendering quality across all three metrics and the shortest runtime per trajectory. Figure~\ref{fig:scenegen} further shows consistent structure and texture far from the input viewpoint.

\paragraph{Long-distance novel-view rendering.}
To assess novel-view reconstruction beyond the InteriorGS benchmark, we evaluate long trajectories in seven large-scale real scenes (five outdoor and two indoor) from OverMaps360~\citep{OverMaps360_50}. Each method generates panoramas along the same trajectory and reconstructs a 3DGS scene, which is evaluated from held-out viewpoints. Table~\ref{tab:render_overmaps} shows that \method{} achieves higher PSNR and SSIM and lower LPIPS than both baselines. Figure~\ref{fig:res_render} further shows more stable structure and appearance at viewpoints far from the input view.

\subsection{Ablation Study}
\label{sec:ablation}

\paragraph{RGB-D completion.}
Table~\ref{tab:completion_ablation} isolates the contributions of depth control and historical context. Removing either degrades RGB and depth completion, with the largest depth error increase when depth control is removed.

\paragraph{Adjacency graph.}
Table~\ref{tab:ablation_adj} compares the full model with variants removing the graph or its adjacency loss on InteriorGS. The full model reduces uncovered holes and improves rendering quality. Figure~\ref{fig:ablation_adj} shows smoother, more coherent surfaces with the adjacency constraint.

\paragraph{Active planning.}
Fixing the completion model, the incremental update, and the total node budget, we swap only the trajectory selector: a random policy sampling uniformly from the feasibility-filtered candidates, a fixed-forward policy taking the frontal candidate whenever feasible, and our active planner. All three share the same candidate set, feasibility check, and step-shrinking fallback, so the comparison targets reward-driven direction selection alone. We plot depth-correct coverage against node count on the same held-out views. As shown in Figure~\ref{fig:ablation_plan}, the active planner consistently attains higher coverage under the same budget, indicating stronger exploration efficiency.

%% file: sec/discussion.tex
\section{Conclusion}
We present \method{}, a framework for world exploration through incremental panoramic node generation. Starting from a single RGB panorama, \method{} builds up the world one panoramic node at a time by coupling joint RGB-D completion, adjacency-aware Gaussian updates, and active trajectory planning within a shared panoramic representation. Experiments on panoramic RGB-D completion and world exploration show that \method{} generates renderable Gaussian worlds with consistent appearance and geometry along the trajectory, while remaining more efficient than panoramic-video-based baselines. We hope that the sparse-node view of world exploration and the panoramic node abstraction can serve as a compact foundation for future interactive and open-ended world generation systems.

%% file: sec/appendix.tex
\begin{figure*}[!t]
\centering
\includegraphics[width=\textwidth,keepaspectratio]{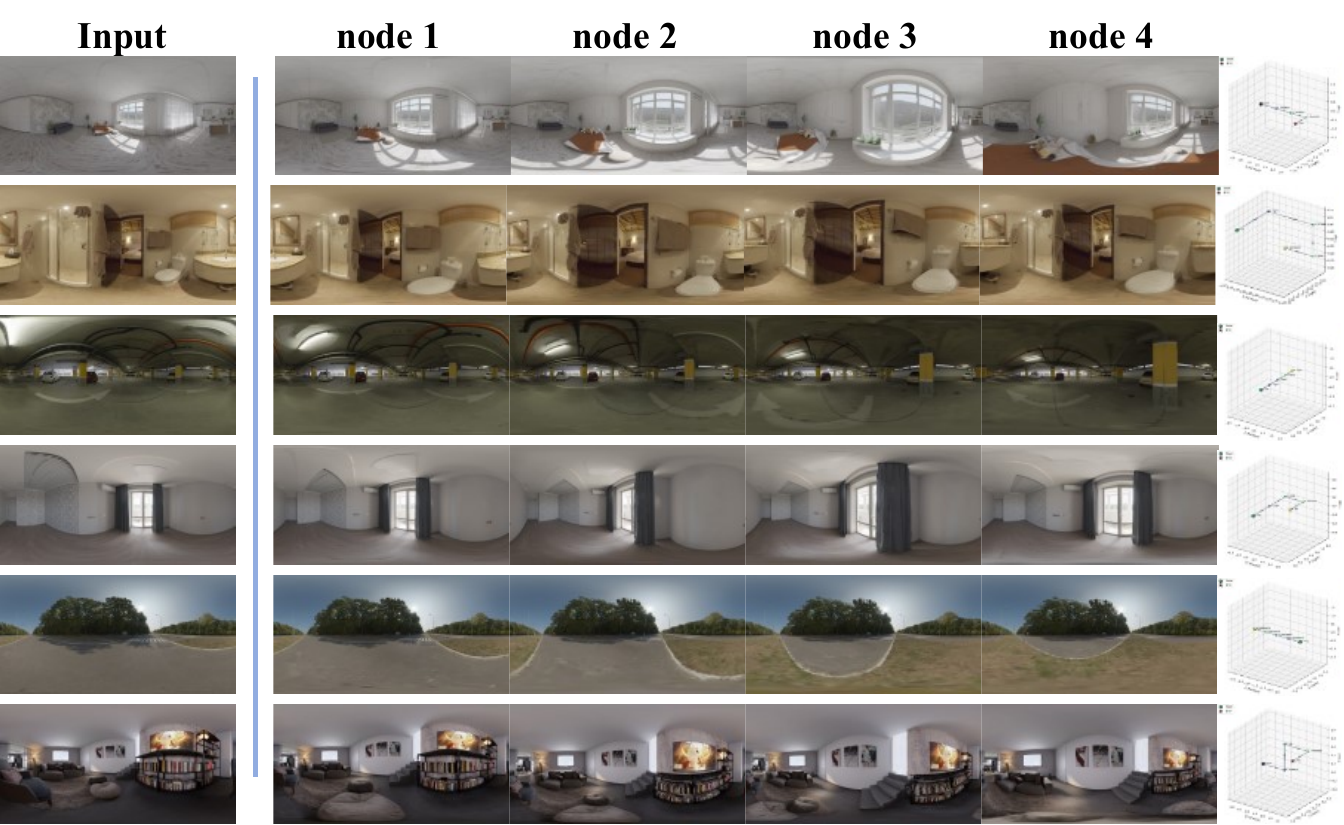}
\caption{Additional incremental 3D generation results. Novel views at each planned node across indoor and outdoor scenes.}
\label{fig:supp_gen}
\end{figure*}

\section{Implementation Details}
\label{app:implementation}
\subsection{Hyperparameters}
\label{app:hyperparameters}
Table~\ref{tab:hyperparams} lists the hyperparameters of \method{}, grouped by the three modules of Section~\ref{sec:method}.

\begin{table}[!htb]
\centering\small
\caption{Reference hyperparameters used in \method{}.}
\label{tab:hyperparams}
\begin{adjustbox}{max width=\linewidth}
\begin{tabular}{ll}
\toprule
Setting & Value\\
\midrule
\multicolumn{2}{l}{\textit{Panoramic RGB-D completion}}\\
\midrule
ERP panorama resolution & $640\times1280$\\
Separator band $S$ width & 16 pixels\\
DiT LoRA rank / alpha & 64 / 64\\
Learning rate / weight decay & $10^{-5}$ / $0.01$\\
ODE steps (standard / Lightning) & 40 / 4\\
Hole loss weight $\lambda$ & 1.0\\
\midrule
\multicolumn{2}{l}{\textit{Incremental update}}\\
\midrule
Gaussian optimization steps (init / per update) & 800 / 100\\
Sliding-window size $w$ & 4\\
Normal-to-tangential scale ratio & 0.6\\
Surface loss $\mathcal L_S$ weight & 0.05\\
\midrule
\multicolumn{2}{l}{\textit{Active trajectory planning}}\\
\midrule
Preview render resolution & $160\times320$\\
Candidate directions & 6\\
Step-length multipliers of $s$ & $\{0.5, 1.0, 1.5\}$\\
Angular shift $\alpha$ & $30^{\circ}$\\
Clearance $\delta$ & $0.1\,s_0$\\
\bottomrule
\end{tabular}
\end{adjustbox}
\end{table}

\subsection{Training Details}
\label{app:context_training}
After the main RGB-D completion fine-tuning, we perform an additional context-conditioned training stage on Matterport3D360 for $3{,}000$ steps. We use camera poses to sample pairs of panoramic frames with overlapping fields of view. One frame provides the historical RGB-D context, and the other is randomly masked and used as the target. The VAE latents of the historical context remain clean, while noise and the training loss are applied only to the target latents. This stage updates the DiT LoRA parameters and the depth-control branch.

\subsection{Training Mask Construction}
\label{app:mask}
To cover missing regions of varying scales and shapes in panoramic rendering, we construct incomplete RGB-D samples using a mixed-shape mask. We first sample a target missing ratio $r\sim\mathcal{U}(0.10,0.60)$, and then combine six types of binary primitives: boundary blocks, wavy lines, parallel stripes, wavy bands, scattered points, and boundary trails. This design reflects the observation that holes in panoramic novel views concentrate near the poles and often appear as elongated stripes. Based on our experiments, the sampling weights are set to $0.10$, $0.28$, $0.25$, $0.25$, $0.06$, and $0.06$. The mask is the union of the sampled primitives, and sampling stops once the coverage reaches the target ratio or the primitive count reaches the limit. To preserve panoramic seam continuity, polylines and polygons that cross the left and right boundaries are drawn with horizontal periodicity.

\begin{figure*}[!t]
\centering
\includegraphics[width=\linewidth,height=.32\textheight,keepaspectratio]{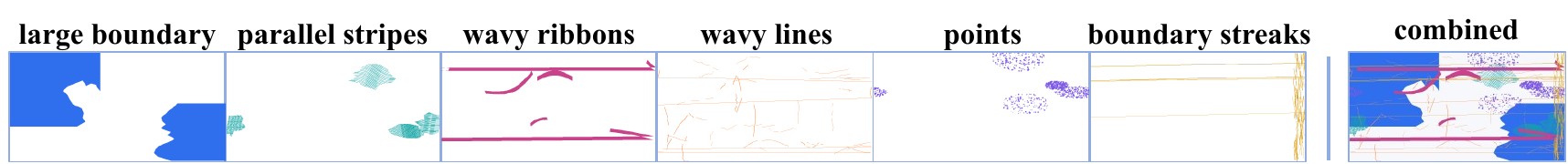}
\caption{Examples of training masks.}
\label{fig:mask}
\end{figure*}

The same mask $M$ is applied to both RGB and depth: missing RGB pixels are filled with black and missing depth values are set to zero, producing a spatially consistent incomplete RGB-D editing condition. The training supervision retains the complete RGB-D. The joint mask used for loss computation replicates the same $M$ across the RGB and depth halves, zeros out the separator band, and is mapped to the latent space via nearest-neighbor interpolation. Representative examples are shown in Figure~\ref{fig:mask}.

\subsection{Derivation of the Adjacency Affinity}
\label{app:adjacency}
In 3DGS, each Gaussian is parameterized by a center $\boldsymbol\mu$, a covariance $\Sigma$, and an opacity $o$, and its alpha response at an arbitrary point $\mathbf x$ is
\begin{equation}
\alpha(\mathbf x) = o\,\exp\!\bigl(-\tfrac{1}{2}(\mathbf x-\boldsymbol\mu)^\top\Sigma^{-1}(\mathbf x-\boldsymbol\mu)\bigr).
\end{equation}
Evaluating this response at the center of a neighboring Gaussian gives the alpha contributed by Gaussian $j$ at the center of Gaussian $i$,
\begin{align}
\alpha_{i\to j} &= o_j\,\exp\!\bigl(-\tfrac{1}{2}\Delta_{ij}^\top\Sigma_j^{-1}\Delta_{ij}\bigr),\\
\Delta_{ij} &= \boldsymbol\mu_j-\boldsymbol\mu_i,
\end{align}
and symmetrically $\alpha_{j\to i}=o_i\exp\!\bigl(-\tfrac{1}{2}\Delta_{ij}^\top\Sigma_i^{-1}\Delta_{ij}\bigr)$. Their geometric mean
\begin{equation}
\sqrt{\alpha_{i\to j}\cdot\alpha_{j\to i}} = \sqrt{o_i\,o_j}\cdot\exp\!\Bigl(-\tfrac{1}{4}\bigl(\Delta_{ij}^\top\Sigma_i^{-1}\Delta_{ij}+\Delta_{ij}^\top\Sigma_j^{-1}\Delta_{ij}\bigr)\Bigr)
\end{equation}
provides a symmetric measure of mutual response between the two Gaussians. Taking its negative logarithm yields the adjacency affinity used in the main text (Section~\ref{sec:reconstruction}),
\begin{equation}
\begin{aligned}
\rho_{ij} &= -\log\sqrt{\alpha_{i\to j}\,\alpha_{j\to i}}\\
 &=\tfrac{1}{4}\bigl(\Delta_{ij}^\top\Sigma_i^{-1}\Delta_{ij}+\Delta_{ij}^\top\Sigma_j^{-1}\Delta_{ij}\bigr)\\
 &\quad - \tfrac{1}{2}(\log o_i+\log o_j).
\end{aligned}
\end{equation}
A smaller $\rho_{ij}$ corresponds to a larger geometric-mean alpha, indicating that the two centers lie within each other's response range with sufficient opacity.

\subsection{Artifact Detection}
\label{app:artifact}

\begin{figure}[!htb]
\centering
\includegraphics[width=\linewidth]{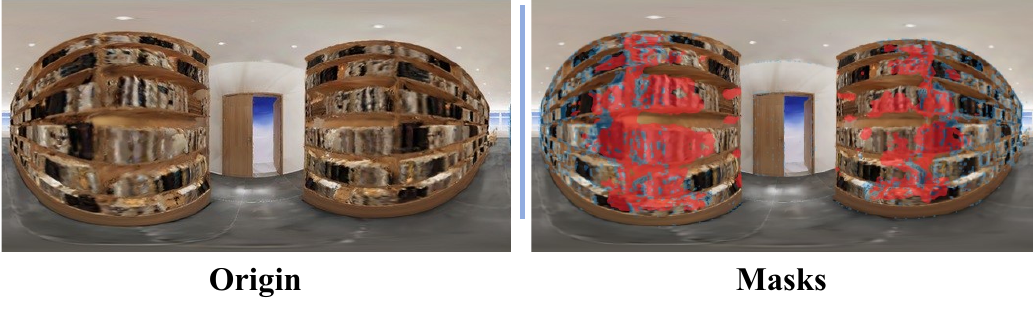}
\caption{Artifact detection results. Detected regions are marked as red.}
\label{fig:supp_difix}
\end{figure}
Apart from the holes $H_t$ caused by insufficient alpha coverage, the rendered view also suffers from artifacts in poorly observed regions. Feeding these artifacts back as supervision would propagate the error into $\mathcal G$.

To address this, we employ a pretrained enhancement model~\citep{wu2025difix3d+} to extract features from $\hat I_t$ and historical images $\{I_k\}_{k<t}$, and aggregate the historical features into a reference bank $\mathcal M$. For a patch feature of the current render at location $p$, we retrieve its $k$-NN cosine similarity $\kappa_p$ in $\mathcal M$ and take $S_t(p)=1-\kappa_p$ as the artifact score. An adaptive threshold binarizes it into the artifact mask $B_t=\ind[S_t>\tau_a]$, which is merged with the hole mask $H_t$ to yield the regeneration mask of the current step, $M_t = B_t\cup H_t$. Figure~\ref{fig:supp_difix} shows examples of the detected artifact regions.

\begin{figure*}[!t]
\centering
\includegraphics[width=\linewidth,height=.32\textheight,keepaspectratio]{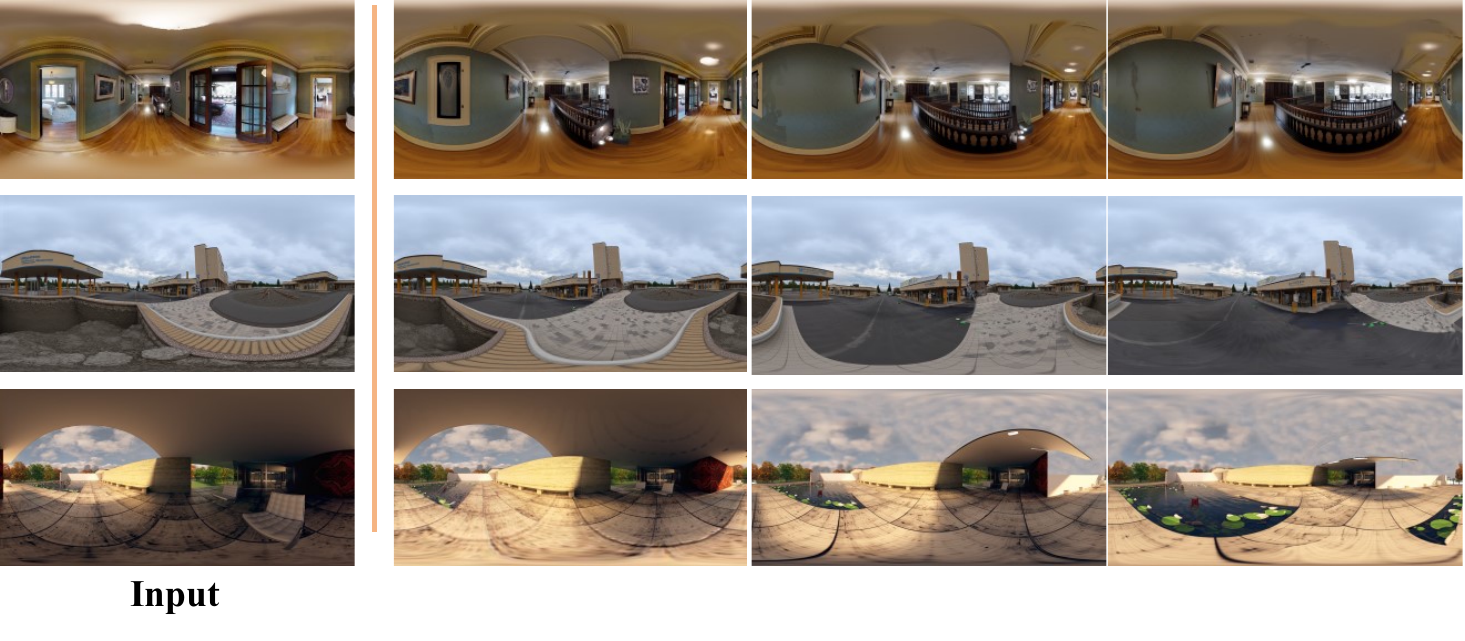}
\caption{Additional results at large viewpoint offsets on indoor and outdoor scenes. \method{} preserves appearance and geometry far from the input view.}
\label{fig:supp_long}
\end{figure*}

\section{Ablation Studies}
\label{app:ablations}

\subsection{Panoramic Node Density}
\begin{figure}[!htb]
\centering
\includegraphics[width=.80\linewidth]{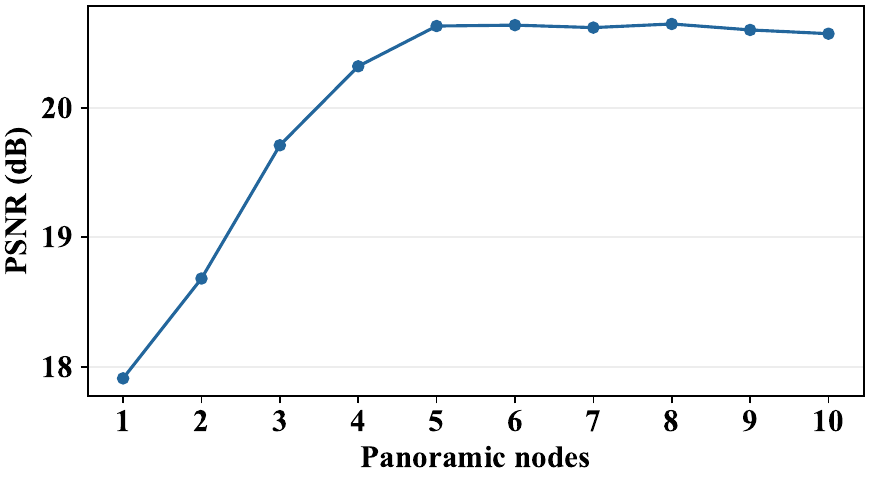}
\caption{Effect of panoramic node count and spacing.}
\label{fig:node_count_ablation}
\end{figure}

We vary the number and spacing of panoramic nodes on the same InteriorGS trajectories while keeping the remaining pipeline unchanged. As shown in Figure~\ref{fig:node_count_ablation}, rendering quality quickly stabilizes as the node budget increases, suggesting that \method{} does not rely on dense node sampling.

\subsection{Initial Depth Sensitivity}
\label{app:ablation_depth}
We further test the sensitivity to the initial depth estimate on InteriorGS with $20$ scenes, two trajectories per scene, and the same $8$-node setting. As shown in Table~\ref{tab:app_ablation_depth}, more accurate initial depth improves the final rendering quality. The predicted-depth and noisy predicted-depth variants do not collapse, but accurate depth remains beneficial.

\begin{table}[!htb]
\centering\small
\caption{Sensitivity to the initial depth estimate.}
\label{tab:app_ablation_depth}
\begin{adjustbox}{max width=\linewidth}
\begin{tabular}{lcccc}
\toprule
Initial depth & Initial AbsRel $\downarrow$ & Mean PSNR $\uparrow$ & Mean LPIPS $\downarrow$ & Mean AbsRel $\downarrow$\\
\midrule
Ground truth & \textbf{0.000} & \textbf{21.31} & \textbf{0.128} & \textbf{0.279}\\
Predicted & 0.210 & 20.14 & 0.215 & 0.330\\
Predicted + $10\%$ noise & 0.310 & 18.18 & 0.355 & 0.341\\
\bottomrule
\end{tabular}
\end{adjustbox}
\end{table}

\subsection{Active Planning Coverage}
\label{app:ablation_planning_coverage}
\begin{figure}[!htb]
\centering
\includegraphics[width=0.74\linewidth]{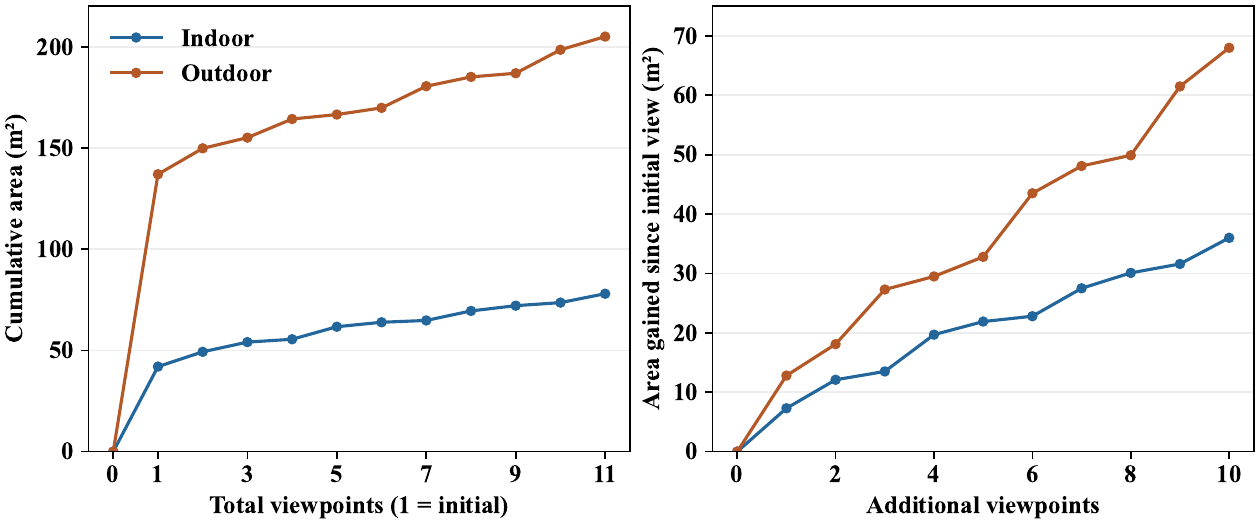}
\caption{Explored area under representative target scenarios.}
\label{fig:area_target_scenario}
\end{figure}

To assess the scene exploration ability of active planning, we measure cumulative explored area as the number of panoramic viewpoints increases. We average results over three InteriorGS indoor scenes and three OverMaps360~\citep{OverMaps360_50} outdoor scenes. Figure~\ref{fig:area_target_scenario} shows that the planner progressively expands coverage with a sparse sequence of viewpoints.

\section{Additional Results}
\label{app:results}

\subsection{Runtime Analysis}
\label{app:runtime}
Table~\ref{tab:app_runtime} separates generation and reconstruction time on the InteriorGS dataset. The $40$-step and $4$-step completion schedules are compared in Table~\ref{tab:app_ode}: the shorter schedule is faster, with a modest reduction in RGB quality.

\begin{table}[!htb]
\centering\small
\caption{Detailed runtime comparison.}
\label{tab:app_runtime}
\begin{adjustbox}{max width=\linewidth}
\begin{tabular}{lccc}
\toprule
Method & Generation (s) & Reconstruction (s) & Total (min)\\
\midrule
OmniRoam & 657.77 & 566.77 & 20.41\\
Matrix-3D & 1636.85 & 539.90 & 36.28\\
\textbf{Ours} & \textbf{39.35} & \textbf{114.50} & \textbf{2.56}\\
\bottomrule
\end{tabular}
\end{adjustbox}
\end{table}

\begin{table}[!htb]
\centering\small
\caption{Completion quality and inference time by ODE step count.}
\label{tab:app_ode}
\begin{adjustbox}{max width=\linewidth}
\begin{tabular}{rccccc}
\toprule
ODE steps & PSNR $\uparrow$ & LPIPS $\downarrow$ & AbsRel $\downarrow$ & $\delta_1$ $\uparrow$ & Time (s) $\downarrow$\\
\midrule
4 & 28.139 & 0.063 & \textbf{0.235} & 0.960 & \textbf{4.767}\\
40 & \textbf{28.866} & \textbf{0.053} & 0.254 & \textbf{0.963} & 12.306\\
\bottomrule
\end{tabular}
\end{adjustbox}
\end{table}

\subsection{Incremental 3D Generation Results}
\label{app:supp_gen}
Figure~\ref{fig:supp_gen} presents additional indoor and outdoor generation results. Figure~\ref{fig:supp_long} presents further results on different indoor and outdoor scenes at large viewpoint offsets.

\enlargethispage{3\baselineskip}
\section{Limitations and Discussion}
\label{app:limitations}
\method{} depends on the quality of the generative model and the depth estimator, and geometric drift may still occur in challenging cases. Its performance on longer-range scenarios, such as driving-scale roaming, requires further validation and refinement, which we leave to future work.

%% file: main.bbl
\begin{thebibliography}{26}
\providecommand{\natexlab}[1]{#1}
\providecommand{\url}[1]{\texttt{#1}}
\expandafter\ifx\csname urlstyle\endcsname\relax
  \providecommand{\doi}[1]{doi: #1}\else
  \providecommand{\doi}{doi: \begingroup \urlstyle{rm}\Url}\fi

\bibitem[Chang et~al.(2017)Chang, Dai, Funkhouser, Halber, Niessner, Savva, Song, Zeng, and Zhang]{chang2017matterport3d}
Angel Chang, Angela Dai, Thomas Funkhouser, Maciej Halber, Matthias Niessner, Manolis Savva, Shuran Song, Andy Zeng, and Yinda Zhang.
\newblock Matterport3d: Learning from rgb-d data in indoor environments.
\newblock \emph{arXiv preprint arXiv:1709.06158}, 2017.

\bibitem[Charatan et~al.(2024)Charatan, Li, Tagliasacchi, and Sitzmann]{charatan2024pixelsplat}
David Charatan, Sizhe~Lester Li, Andrea Tagliasacchi, and Vincent Sitzmann.
\newblock pixelsplat: 3d gaussian splats from image pairs for scalable generalizable 3d reconstruction.
\newblock In \emph{2024 IEEE/CVF Conference on Computer Vision and Pattern Recognition (CVPR)}, pages 19457--19467. IEEE, 2024.

\bibitem[Chen et~al.(2024)Chen, Xu, Zheng, Zhuang, Pollefeys, Geiger, Cham, and Cai]{chen2024mvsplat}
Yuedong Chen, Haofei Xu, Chuanxia Zheng, Bohan Zhuang, Marc Pollefeys, Andreas Geiger, Tat-Jen Cham, and Jianfei Cai.
\newblock Mvsplat: Efficient 3d gaussian splatting from sparse multi-view images.
\newblock In \emph{European Conference on Computer Vision}, pages 370--386. Springer, 2024.

\bibitem[Ge et~al.(2026)Ge, Pan, Zhang, Li, Zhang, Zhang, Wan, Lin, Zhang, Liang, Li, Jiang, Du, Yang, and Qi]{ge2026airsim360}
Xian Ge, Yuling Pan, Yuhang Zhang, Xiang Li, Weijun Zhang, Dizhe Zhang, Zhaoliang Wan, Xin Lin, Xiangkai Zhang, Juntao Liang, Xiangtai Li, WenJie Jiang, Bo Du, Ming-Hsuan Yang, and Lu Qi.
\newblock {AirSim360}: A panoramic simulation platform within drone view.
\newblock In \emph{Proceedings of the IEEE/CVF Conference on Computer Vision and Pattern Recognition}, pages 26931--26940, 2026.

\bibitem[HY-World et~al.(2026)HY-World, Cao, Zuo, Wang, Zhang, Wu, Liu, Gong, Liu, Yuan, et~al.]{hyworld2026}
Team HY-World, Chenjie Cao, Xuhui Zuo, Zhenwei Wang, Yisu Zhang, Junta Wu, Zhenyang Liu, Yuning Gong, Yang Liu, Bo Yuan, et~al.
\newblock Hy-world 2.0: A multi-modal world model for reconstructing, generating, and simulating 3d worlds.
\newblock \emph{arXiv preprint arXiv:2604.14268}, 2026.

\bibitem[Kerbl et~al.(2023)Kerbl, Kopanas, Leimk{\"u}hler, Drettakis, et~al.]{kerbl2023gaussians}
Bernhard Kerbl, Georgios Kopanas, Thomas Leimk{\"u}hler, George Drettakis, et~al.
\newblock 3d gaussian splatting for real-time radiance field rendering.
\newblock \emph{ACM Transactions on Graphics (ToG)}, 42\penalty0 (4):\penalty0 139--1, 2023.

\bibitem[Li et~al.(2024)Li, Ku, Yen, Liu, Liu, Chen, Kuo, and Sun]{li2024genrc}
Ming-Feng Li, Yueh-Feng Ku, Hong-Xuan Yen, Chi Liu, Yu-Lun Liu, Albert~YC Chen, Cheng-Hao Kuo, and Min Sun.
\newblock Genrc: Generative 3d room completion from sparse image collections.
\newblock In \emph{European Conference on Computer Vision}, pages 146--163. Springer, 2024.

\bibitem[Liang et~al.(2025)Liang, Cao, Goel, Qian, Korolev, Terzopoulos, Plataniotis, Tulyakov, and Ren]{liang2025wonderland}
Hanwen Liang, Junli Cao, Vidit Goel, Guocheng Qian, Sergei Korolev, Demetri Terzopoulos, Konstantinos~N Plataniotis, Sergey Tulyakov, and Jian Ren.
\newblock Wonderland: Navigating 3d scenes from a single image.
\newblock In \emph{Proceedings of the IEEE/CVF Conference on Computer Vision and Pattern Recognition}, pages 798--810. IEEE, 2025.

\bibitem[Lin et~al.(2024)Lin, Wang, and Yang]{lin2024sdxllightning}
Shanchuan Lin, Anran Wang, and Xiao Yang.
\newblock Sdxl-lightning: Progressive adversarial diffusion distillation.
\newblock \emph{arXiv preprint arXiv:2402.13929}, 2024.

\bibitem[Lin et~al.(2026)Lin, Song, Zhang, Lu, Li, Du, Yang, Nguyen, and Qi]{lin2025dap}
Xin Lin, Meixi Song, Dizhe Zhang, Wenxuan Lu, Haodong Li, Bo Du, Ming-Hsuan Yang, Truong Nguyen, and Lu Qi.
\newblock Depth any panoramas: A foundation model for panoramic depth estimation.
\newblock In \emph{Proceedings of the IEEE/CVF Conference on Computer Vision and Pattern Recognition}, pages 26835--26844, 2026.

\bibitem[Liu et~al.(2025)Liu, Lin, Li, and Yang]{liu2025dynamicscaler}
Jinxiu Liu, Shaoheng Lin, Yinxiao Li, and Ming-Hsuan Yang.
\newblock Dynamicscaler: Seamless and scalable video generation for panoramic scenes.
\newblock In \emph{Proceedings of the IEEE/CVF Conference on Computer Vision and Pattern Recognition}, pages 6144--6153. IEEE, 2025.

\bibitem[Liu et~al.(2026)Liu, Lin, Li, Yang, Wang, Sunkavalli, Hold-Geoffroy, Tan, Zhang, Xie, et~al.]{liu2026omniroam}
Yuheng Liu, Xin Lin, Xinke Li, Baihan Yang, Chen Wang, Kalyan Sunkavalli, Yannick Hold-Geoffroy, Hao Tan, Kai Zhang, Xiaohui Xie, et~al.
\newblock Omniroam: World wandering via long-horizon panoramic video generation.
\newblock \emph{arXiv preprint arXiv:2603.30045}, 2026.

\bibitem[OverTheReality(2026)]{OverMaps360_50}
OverTheReality.
\newblock {OverMaps360-50 Dataset}.
\newblock Hugging Face Datasets, 2026.

\bibitem[Paliwal et~al.(2025)Paliwal, Zhou, Tsarov, and Kalantari]{paliwal2025panodreamer}
Avinash Paliwal, Xilong Zhou, Andrii Tsarov, and Nima Kalantari.
\newblock Panodreamer: Optimization-based single image to 360 3d scene with diffusion.
\newblock In \emph{Proceedings of the SIGGRAPH Asia 2025 Conference Papers}, pages 1--10, 2025.

\bibitem[Schneider et~al.(2025)Schneider, H{\"o}llein, and Nie{\ss}ner]{schneider2025worldexplorer}
Manuel-Andreas Schneider, Lukas H{\"o}llein, and Matthias Nie{\ss}ner.
\newblock Worldexplorer: Towards generating fully navigable 3d scenes.
\newblock In \emph{Proceedings of the SIGGRAPH Asia 2025 Conference Papers}, pages 1--11, 2025.

\bibitem[Sun et~al.(2025)Sun, Chen, Liu, Chen, Duan, Zhu, Zhang, and Wang]{sun2025dimensionx}
Wenqiang Sun, Shuo Chen, Fangfu Liu, Zilong Chen, Yueqi Duan, Jun Zhu, Jun Zhang, and Yikai Wang.
\newblock Dimensionx: Create any 3d and 4d scenes from a single image with decoupled video diffusion.
\newblock In \emph{Proceedings of the IEEE/CVF International Conference on Computer Vision}, pages 13695--13706. IEEE, 2025.

\bibitem[Team et~al.(2025{\natexlab{a}})Team, Wang, Liu, Wu, Gu, Wang, Zuo, Huang, Li, Zhang, et~al.]{hunyuanworld2025}
HunyuanWorld Team, Zhenwei Wang, Yuhao Liu, Junta Wu, Zixiao Gu, Haoyuan Wang, Xuhui Zuo, Tianyu Huang, Wenhuan Li, Sheng Zhang, et~al.
\newblock Hunyuanworld 1.0: Generating immersive, explorable, and interactive 3d worlds from words or pixels.
\newblock \emph{arXiv preprint arXiv:2507.21809}, 2025{\natexlab{a}}.

\bibitem[Team et~al.(2025{\natexlab{b}})]{interiorgs2025}
MTI SpatialVerse~Research Team et~al.
\newblock Interiorgs: A 3d gaussian splatting dataset of semantically labeled indoor scenes, 2025{\natexlab{b}}.

\bibitem[Wang et~al.(2025)Wang, Liu, Chi, and Duan]{wang2025videoscene}
Hanyang Wang, Fangfu Liu, Jiawei Chi, and Yueqi Duan.
\newblock Videoscene: Distilling video diffusion model to generate 3d scenes in one step.
\newblock In \emph{Proceedings of the IEEE/CVF Conference on Computer Vision and Pattern Recognition}, pages 16475--16485. IEEE, 2025.

\bibitem[Wang et~al.(2026)Wang, Chen, Ma, Guo, Zhang, and Zhang]{wang2026one2scene}
Pengfei Wang, Liyi Chen, Zhiyuan Ma, Yanjun Guo, Guowen Zhang, and Lei Zhang.
\newblock One2scene: Geometric consistent explorable 3d scene generation from a single image.
\newblock \emph{arXiv preprint arXiv:2602.19766}, 2026.

\bibitem[Wang et~al.(2024)Wang, Li, Mou, Cheng, and Zhang]{wang2024dvd}
Qian Wang, Weiqi Li, Chong Mou, Xinhua Cheng, and Jian Zhang.
\newblock 360dvd: Controllable panorama video generation with 360-degree video diffusion model.
\newblock In \emph{Proceedings of the IEEE/CVF Conference on Computer Vision and Pattern Recognition}, pages 6913--6923. IEEE, 2024.

\bibitem[Wu et~al.(2025{\natexlab{a}})Wu, Li, Zhou, Lin, Gao, Yan, Yin, Bai, Xu, Chen, et~al.]{qwen2025image}
Chenfei Wu, Jiahao Li, Jingren Zhou, Junyang Lin, Kaiyuan Gao, Kun Yan, Sheng-ming Yin, Shuai Bai, Xiao Xu, Yilei Chen, et~al.
\newblock Qwen-image technical report.
\newblock \emph{arXiv preprint arXiv:2508.02324}, 2025{\natexlab{a}}.

\bibitem[Wu et~al.(2025{\natexlab{b}})Wu, Zhang, Turki, Ren, Gao, Shou, Fidler, Gojcic, and Ling]{wu2025difix3d+}
Jay~Zhangjie Wu, Yuxuan Zhang, Haithem Turki, Xuanchi Ren, Jun Gao, Mike~Zheng Shou, Sanja Fidler, Zan Gojcic, and Huan Ling.
\newblock Difix3d+: Improving 3d reconstructions with single-step diffusion models.
\newblock In \emph{2025 IEEE/CVF Conference on Computer Vision and Pattern Recognition (CVPR)}, pages 26024--26035. IEEE, 2025{\natexlab{b}}.

\bibitem[Wu et~al.(2023)Wu, Zheng, and Cham]{wu2024panodiffusion}
Tianhao Wu, Chuanxia Zheng, and Tat-Jen Cham.
\newblock Panodiffusion: 360-degree panorama outpainting via diffusion.
\newblock \emph{arXiv preprint arXiv:2307.03177}, 2023.

\bibitem[Yang et~al.(2025)Yang, Ge, Li, Chen, Li, An, Kang, Xue, Xu, Yin, et~al.]{yang2025matrix3d}
Zhongqi Yang, Wenhang Ge, Yuqi Li, Jiaqi Chen, Haoyuan Li, Mengyin An, Fei Kang, Hua Xue, Baixin Xu, Yuyang Yin, et~al.
\newblock Matrix-3d: Omnidirectional explorable 3d world generation.
\newblock \emph{arXiv preprint arXiv:2508.08086}, 2025.

\bibitem[Zhang et~al.(2025)Zhang, Li, Fei, Liu, and Duan]{zhang2025scenesplatter}
Shengjun Zhang, Jinzhao Li, Xin Fei, Hao Liu, and Yueqi Duan.
\newblock Scene splatter: Momentum 3d scene generation from single image with video diffusion model.
\newblock In \emph{Proceedings of the IEEE/CVF Conference on Computer Vision and Pattern Recognition}, pages 6089--6098. IEEE, 2025.

\end{thebibliography}
